\documentclass{article}
\usepackage{ijcai27}

\usepackage{times}
\usepackage{soul}
\usepackage{url}
\usepackage[hidelinks]{hyperref}
\usepackage[utf8]{inputenc}
\usepackage[small]{caption}
\usepackage{graphicx}
\usepackage{amsmath}
\usepackage{amsthm}
\usepackage{booktabs}

\usepackage[linesnumbered,ruled,vlined]{algorithm2e}
\usepackage{amssymb}
\usepackage{tikz}
\usepackage{array}

\newtheorem{theorem}{Theorem}
\newtheorem{lemma}{Lemma}
\newtheorem{corollary}{Corollary}

\title{Homotopy-Class Enumeration with Multi-Solution Jump Point Search}

\author{
Taiquan Sui
\affiliations
Chalmers University of Technology\\
\emails
taiquan@chalmers.se
}

\newcommand{\pair}[3]{\makebox[#1][r]{#2} / \makebox[#1][l]{#3}}

\begin{document}

\maketitle

\begin{abstract}
On 8-connected grids, the $k$ shortest paths often follow the same route
and differ only in move order. Jump Point Search (JPS) prunes such
reorderings, but it is designed to preserve only one shortest path, so
alternative routes might be lost. We show that none is: under strict
no-corner-cutting, JPS pruning retains exactly one walk in every homotopy
class, that is, in every set of walks that can be deformed into one another
without crossing an obstacle, and this walk has minimum cost in its class.
Building on this, Multi-Solution Jump Point Search (MS-JPS) enumerates homotopy
classes in nondecreasing cost, each exactly once, by best-first search
over JPS successors, without the topological signatures of
homotopy-augmented search. On MovingAI room, street, and game maps,
MS-JPS achieved median speedups of 23 to 49 over homotopy-augmented
A$^*$ in time to the tenth class.
\end{abstract}

\section{Introduction}
Computing several different routes between two points, rather than a
single shortest one, has been studied in many settings, including road
networks \cite{DBLP:journals/jea/AbrahamDGW13} and game maps
\cite{DBLP:journals/www/LiCALL23}. A line of work in robotics
distinguishes routes topologically: two routes are different when they
lie in different homotopy classes, that is, when neither can be deformed
into the other without crossing an obstacle
\cite{DBLP:conf/aaai/BhattacharyaKL10,DBLP:journals/arobots/BhattacharyaLK12}.
A local
trajectory optimizer cannot move a path across an obstacle, so planners
optimize candidates from several classes in parallel
\cite{DBLP:conf/ecmr/RosmannHB15}, and a tethered robot may be able to
reach its goal only along routes in certain classes
\cite{DBLP:conf/icra/KimBK14}. Homotopy also separates routes without a
similarity measure or an overlap threshold. We enumerate such routes on
8-connected grids: one least-cost walk per homotopy class, in order of
cost.\footnote{A cleaned-up implementation of MS-JPS is available at\newline
\url{https://github.com/TaiquanSui/Multi-Solution-Jump-Point-Search}.}

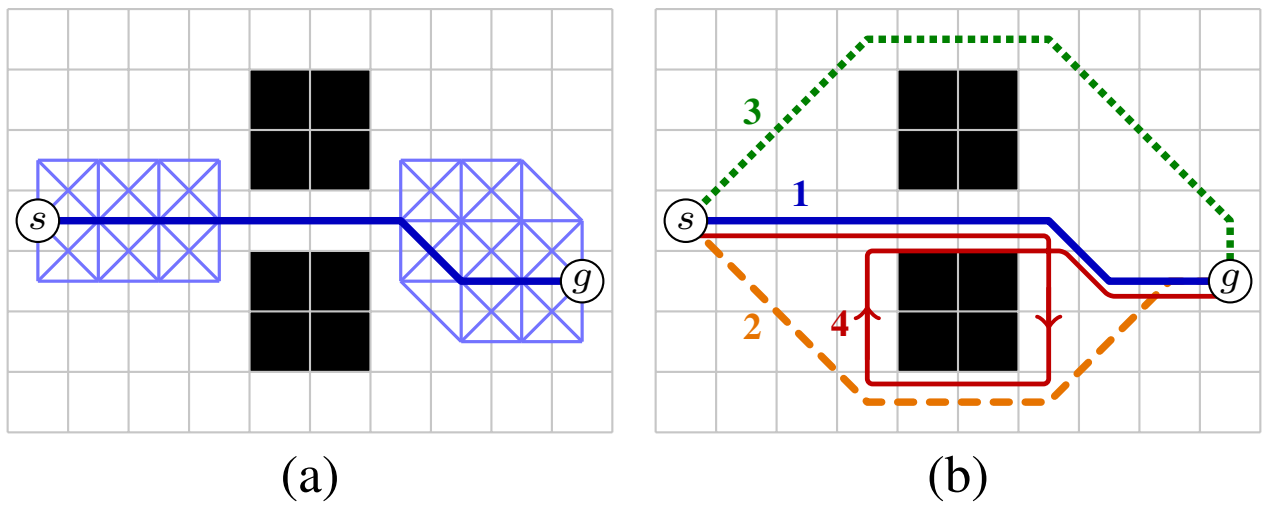
\begin{figure}[t]
    \centering
    \tikzset{
        other/.style={line width=0.6pt, blue!55, line join=round},
        route/.style={line width=1.4pt, line join=round, line cap=round},
        winding/.style={line width=0.9pt, red!75!black, rounded corners=1pt},
        terminal/.style={circle, draw, fill=white, inner sep=0pt, minimum size=8pt, font=\scriptsize},
        tag/.style={font=\scriptsize\bfseries, inner sep=0.5pt}
    }
    \begin{minipage}{0.5\columnwidth}
        \centering
        \begin{tikzpicture}[scale=0.4]
            \fill[black] (4,1) rectangle (6,3) (4,4) rectangle (6,6);
            \draw[gray!45] (0,0) grid (10,7);
            \draw[other] (0.5,2.5) -- (0.5,3.5);
            \draw[other] (0.5,2.5) -- (1.5,2.5);
            \draw[other] (0.5,2.5) -- (1.5,3.5);
            \draw[other] (0.5,3.5) -- (0.5,4.5);
            \draw[other] (0.5,3.5) -- (1.5,2.5);
            \draw[other] (0.5,3.5) -- (1.5,3.5);
            \draw[other] (0.5,3.5) -- (1.5,4.5);
            \draw[other] (0.5,4.5) -- (1.5,3.5);
            \draw[other] (0.5,4.5) -- (1.5,4.5);
            \draw[other] (1.5,2.5) -- (1.5,3.5);
            \draw[other] (1.5,2.5) -- (2.5,2.5);
            \draw[other] (1.5,2.5) -- (2.5,3.5);
            \draw[other] (1.5,3.5) -- (1.5,4.5);
            \draw[other] (1.5,3.5) -- (2.5,2.5);
            \draw[other] (1.5,3.5) -- (2.5,3.5);
            \draw[other] (1.5,3.5) -- (2.5,4.5);
            \draw[other] (1.5,4.5) -- (2.5,3.5);
            \draw[other] (1.5,4.5) -- (2.5,4.5);
            \draw[other] (2.5,2.5) -- (2.5,3.5);
            \draw[other] (2.5,2.5) -- (3.5,2.5);
            \draw[other] (2.5,2.5) -- (3.5,3.5);
            \draw[other] (2.5,3.5) -- (2.5,4.5);
            \draw[other] (2.5,3.5) -- (3.5,2.5);
            \draw[other] (2.5,3.5) -- (3.5,3.5);
            \draw[other] (2.5,3.5) -- (3.5,4.5);
            \draw[other] (2.5,4.5) -- (3.5,3.5);
            \draw[other] (2.5,4.5) -- (3.5,4.5);
            \draw[other] (3.5,2.5) -- (3.5,3.5);
            \draw[other] (3.5,3.5) -- (3.5,4.5);
            \draw[other] (3.5,3.5) -- (4.5,3.5);
            \draw[other] (4.5,3.5) -- (5.5,3.5);
            \draw[other] (5.5,3.5) -- (6.5,3.5);
            \draw[other] (6.5,2.5) -- (6.5,3.5);
            \draw[other] (6.5,2.5) -- (7.5,1.5);
            \draw[other] (6.5,2.5) -- (7.5,2.5);
            \draw[other] (6.5,2.5) -- (7.5,3.5);
            \draw[other] (6.5,3.5) -- (6.5,4.5);
            \draw[other] (6.5,3.5) -- (7.5,2.5);
            \draw[other] (6.5,3.5) -- (7.5,3.5);
            \draw[other] (6.5,3.5) -- (7.5,4.5);
            \draw[other] (6.5,4.5) -- (7.5,3.5);
            \draw[other] (6.5,4.5) -- (7.5,4.5);
            \draw[other] (7.5,1.5) -- (7.5,2.5);
            \draw[other] (7.5,1.5) -- (8.5,1.5);
            \draw[other] (7.5,1.5) -- (8.5,2.5);
            \draw[other] (7.5,2.5) -- (7.5,3.5);
            \draw[other] (7.5,2.5) -- (8.5,1.5);
            \draw[other] (7.5,2.5) -- (8.5,2.5);
            \draw[other] (7.5,2.5) -- (8.5,3.5);
            \draw[other] (7.5,3.5) -- (7.5,4.5);
            \draw[other] (7.5,3.5) -- (8.5,2.5);
            \draw[other] (7.5,3.5) -- (8.5,3.5);
            \draw[other] (7.5,3.5) -- (8.5,4.5);
            \draw[other] (7.5,4.5) -- (8.5,3.5);
            \draw[other] (7.5,4.5) -- (8.5,4.5);
            \draw[other] (8.5,1.5) -- (8.5,2.5);
            \draw[other] (8.5,1.5) -- (9.5,1.5);
            \draw[other] (8.5,1.5) -- (9.5,2.5);
            \draw[other] (8.5,2.5) -- (8.5,3.5);
            \draw[other] (8.5,2.5) -- (9.5,1.5);
            \draw[other] (8.5,2.5) -- (9.5,2.5);
            \draw[other] (8.5,2.5) -- (9.5,3.5);
            \draw[other] (8.5,3.5) -- (8.5,4.5);
            \draw[other] (8.5,3.5) -- (9.5,2.5);
            \draw[other] (8.5,3.5) -- (9.5,3.5);
            \draw[other] (8.5,4.5) -- (9.5,3.5);
            \draw[other] (9.5,1.5) -- (9.5,2.5);
            \draw[other] (9.5,2.5) -- (9.5,3.5);
            \draw[route, blue!75!black] (0.5,3.5) -- (6.5,3.5) -- (7.5,2.5) -- (9.5,2.5);
            \node[terminal] at (0.5,3.5) {$s$};
            \node[terminal] at (9.5,2.5) {$g$};
        \end{tikzpicture}

        (a)
    \end{minipage}%
    \begin{minipage}{0.5\columnwidth}
        \centering
        \begin{tikzpicture}[scale=0.4]
            \fill[black] (4,1) rectangle (6,3) (4,4) rectangle (6,6);
            \draw[gray!45] (0,0) grid (10,7);
            \draw[route, green!50!black, line cap=butt, densely dotted] (0.5,3.5) -- (3.5,6.5) -- (6.5,6.5) -- (9.5,3.5) -- (9.5,2.5);
            \draw[route, orange!90!black, dashed] (0.5,3.5) -- (3.5,0.5) -- (6.5,0.5) -- (8.5,2.5) -- (9.5,2.5);
            \draw[winding] (0.7,3.25) -- (6.5,3.25) -- (6.5,0.8) -- (3.5,0.8)
                -- (3.5,3.0) -- (6.75,3.0) -- (7.5,2.25) -- (9.3,2.25);
            \draw[winding, ->] (6.5,2.4) -- (6.5,1.7);
            \draw[winding, ->] (3.5,1.2) -- (3.5,2.1);
            \draw[route, blue!75!black] (0.5,3.5) -- (6.5,3.5) -- (7.5,2.5) -- (9.5,2.5);
            \node[terminal] at (0.5,3.5) {$s$};
            \node[terminal] at (9.5,2.5) {$g$};
            \node[tag, blue!75!black] at (2.4,3.95) {1};
            \node[tag, orange!90!black] at (1.6,1.75) {2};
            \node[tag, green!50!black] at (1.6,5.3) {3};
            \node[tag, red!75!black] at (3.05,1.8) {4};
        \end{tikzpicture}

        (b)
    \end{minipage}
    \caption{Paths and routes from $s$ to $g$. Black cells are blocked.
(a)~The 160 simple paths that cost less than any path around the
obstacles. All pass through the gap and lie in one homotopy class. Thin lines show every move that these paths use. The
thick path is the only one that JPS does not prune. (b)~Four walks that MS-JPS reports, each in
its own class and in order of cost: through the gap (walk~1, cost
$8{+}\sqrt{2}$), below the obstacles (walk~2, $4{+}5\sqrt{2}$), above them
(walk~3, $4{+}6\sqrt{2}$), and through the gap with a full round of the
lower obstacle (walk~4, $20{+}\sqrt{2}$, drawn slightly shifted).}
    \label{fig:overview}
\end{figure}

Jump Point Search (JPS) \cite{DBLP:conf/aaai/HaraborG11} does not look
like a tool for this task. It returns a single shortest path, and it is
fast because it prunes redundant paths, such as those that differ only in
the order of their moves. Two observations by Sturtevant and
Rabin~\shortcite{DBLP:conf/ijcai/SturtevantR16} suggest that there is
more to it. On an empty map, and in a maze where only one corridor leads
to each place, the canonical ordering behind JPS reaches every cell by
exactly one path. Where a map offers several ways around its obstacles,
the search circles them indefinitely unless it checks for duplicates. We
show that both observations are instances of one theorem: under strict
no-corner-cutting, JPS pruning leaves exactly one walk in every homotopy
class, its \emph{canonical} walk, and this walk is a least-cost member of
its class. With nothing to
go around, there is one class and hence one canonical walk. Around an obstacle,
every further round lies in a new class (Figure~\ref{fig:overview}(b)).
What looks like endless repetition is an enumeration of routes.

This removes two difficulties of enumerating homotopy classes on grids.
First, a single class can contain a vast number of paths that differ only
in the order of straight and diagonal moves, so a raw-grid
$k$-shortest-path algorithm can spend its whole budget inside one class.
In Figure~\ref{fig:overview}(a), 160 simple paths in one class cost
strictly less than any path in another class. JPS pruning keeps one walk of each class.
Second, homotopy-augmented search avoids this redundancy by duplicate
detection, but to recognize that two paths reach the same cell in the
same class, it has to attach a topological signature of the path so far
to every search state \cite{DBLP:conf/aaai/BhattacharyaKL10}. JPS pruning
leaves exactly one path to each of these states, so duplicate detection
has nothing left to detect, and the signature is not needed.

The theorem does not follow from the optimality of JPS, which guarantees
that a shortest path to the goal survives the pruning but says nothing
about the other classes. Our proof is geometric. It shows that JPS
pruning coincides with the normality condition for cube paths in the
square complex of the grid, and a known uniqueness theorem for normal cube
paths \cite{NibloR98} then gives one such walk per class. Local exchanges
that never increase the cost rewrite every walk into this canonical walk.
Two walks are therefore homotopic if and only if they have the same JPS
normal form.

The resulting algorithm is short. \emph{Multi-Solution Jump Point Search}
(MS-JPS) is JPS with two changes: it has no duplicate detection, and it
does not stop at the goal. In effect, it is homotopy-augmented search in
which JPS canonicity replaces the topological signature and jumps skip
the cells between jump points. Each time the goal leaves the priority queue,
MS-JPS reports the canonical walk of a new homotopy class. It reports every
class exactly once and in nondecreasing cost, so every prefix of its output
consists of cheapest classes.
For top-$k$ queries, it suffices to expand each pair of a cell and an
arrival direction at most $k$ times, since walks to the same pair
leave the priority queue in nondecreasing cost.

On MovingAI benchmarks, MS-JPS and homotopy-augmented search reported the
same classes at the same costs wherever both completed a cost range. In top-10 queries on room, street, and
game maps, MS-JPS delivered the tenth cheapest class with median
speedups of 23 to 49; on random maps, where scattered obstacles keep
jumps short, its advantage is small.

\section{Background and Related Work}

\subsection{Problem Definition}\label{sec:problem}

We consider a finite 8-connected grid graph $G=(V,E)$ whose vertices are
the traversable cells. Straight (horizontal or vertical) moves cost $1$
and diagonal moves cost $\sqrt{2}$. Under the strict no-corner-cut model, a diagonal move is
legal only when both adjacent cardinal cells are traversable. A
\emph{walk} $P$ is a sequence of vertices joined by legal moves; its
cost $c(P)$ is the sum of its move costs, and it is \emph{simple}, or a
\emph{simple path}, if no vertex repeats. We assume throughout that the
start $s$ and the goal $g$ lie in the same connected component of $G$.
If $s=g$, we allow the zero-move walk.

Two $s$--$g$ walks are \emph{homotopic} if one can be deformed into the
other, with fixed endpoints, without crossing a blocked cell. To make this
precise, we describe the free space by a complex $X$. Its vertices are the
centers of traversable cells, its edges join cardinally adjacent
traversable cells, and it contains a filled unit square wherever a
$2\times 2$ block of cells is entirely traversable. Every legal move lies
in $X$: a straight move follows an edge, and a diagonal move crosses a
filled square. The deformation must stay in $X$. For a homotopy class $H$, let $d(H)$ be the least cost of a walk
in $H$, and let $d^\star$ be the optimal $s$--$g$ cost.

The $k$-shortest-paths problem asks for up to $k$ distinct $s$--$g$
paths in nondecreasing cost. Since many of these paths can follow the same
route, we instead consider \emph{homotopy-class
enumeration}: report one least-cost walk of each homotopy class of
$s$--$g$ walks, in nondecreasing order of $d(H)$.

\newcommand{\drawgrid}{
    \draw (0,0) grid (3,3);
    \node at (0.5,2.5) {1};
    \node at (1.5,2.5) {2};
    \node at (2.5,2.5) {3};
    \node at (0.5,1.5) {4};
    \node at (1.5,1.5) {\textbf{x}};
    \node at (2.5,1.5) {5};
    \node at (0.5,0.5) {6};
    \node at (1.5,0.5) {7};
    \node at (2.5,0.5) {8};
}

\begin{figure}[t]
    \centering
    \begin{minipage}{0.12\textwidth}
        \centering
        \begin{tikzpicture}[scale=0.64, every node/.style={scale=0.65}]
            \fill[gray!50] (0,0) rectangle (3,1); %
            \fill[gray!50] (0,1) rectangle (1,2);
            \fill[gray!50] (0,2) rectangle (3,3);
            \draw[thick,->] (0.7,1.5) -- (1.3,1.5);
            \drawgrid;
        \end{tikzpicture}

        (a)
    \end{minipage}%
    \begin{minipage}{0.12\textwidth}
        \centering
        \begin{tikzpicture}[scale=0.64, every node/.style={scale=0.65}]
            \fill[gray!50] (0,0) rectangle (3,1);
            \fill[gray!50] (0,1) rectangle (1,3);
            \drawgrid;
            \draw[thick,->] (0.7,0.7) -- (1.3,1.3);
        \end{tikzpicture}
        
        (b)
    \end{minipage}%
    \begin{minipage}{0.12\textwidth}
    \centering
    \begin{tikzpicture}[scale=0.64, every node/.style={scale=0.65}]
        \fill[gray!50] (0,0) rectangle (3,1);
        \fill[gray!50] (0,1) rectangle (1,2);
        \fill[yellow!50] (1,2) rectangle (3,3);
        \fill[black] (0,2) rectangle (1,3); %
        \draw[thick,->] (0.7,1.5) -- (1.3,1.5);
        \drawgrid;
        \node[white] at (0.5,2.5) {1};
    \end{tikzpicture}
        
        (c)
    \end{minipage}%

    \caption{JPS neighbor pruning for (a) a straight move and (b) a
diagonal move in an obstacle-free neighborhood, and (c) a straight move
with an obstacle at cell~1. Gray cells are pruned, white cells are
natural neighbors, yellow cells are forced neighbors, and the black
cell is an obstacle. The arrow is the move from the parent $p$ to $x$.}

    \label{fig:pruning_rules}
\end{figure}
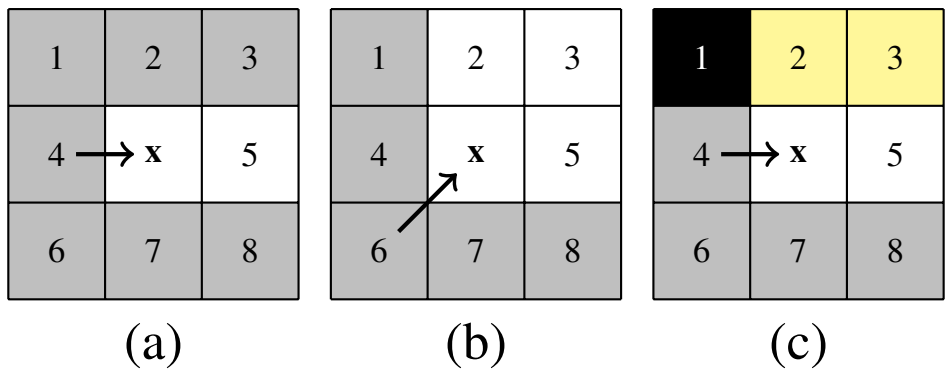

\subsection{Jump Point Search}

JPS is A$^*$ with a specialized successor rule
\cite{DBLP:conf/aaai/HaraborG11}; we use its strict no-corner-cut
variant \cite{DBLP:conf/socs/HaraborG12}. For a move in direction $d$
to $x$, let the parent $p=x-d$ be the preceding grid vertex. The \emph{natural} neighbors of
$x$ are reached by continuing in $d$ and, if $d$ is diagonal, by its two
straight components (Figure~\ref{fig:pruning_rules}(a,b)). In an
obstacle-free neighborhood, every other neighbor is pruned because it has a
bypass around $x$ that is cheaper, or equally cheap and diagonal-first. After a straight move, a side neighbor $n$
of $x$ and, when legal, the forward diagonal next to it are \emph{forced} if
$n$ is traversable but the cell beside $p$ on the same side is blocked,
since the obstacle lengthens every bypass
(Figure~\ref{fig:pruning_rules}(c)). Under no-corner-cutting, diagonal
moves have no forced neighbors.

Toward each natural or forced neighbor, JPS \emph{jumps}: it scans cell by
cell in that direction without inserting intermediate cells into OPEN,
the priority queue of generated but not yet expanded states.
The scan returns the first cell that is the goal or has a forced
neighbor, and it fails, producing no successor, if it runs into an illegal
move first. In a diagonal scan, each visited cell also launches
straight scans along the two components of the diagonal and is returned
if either succeeds. A returned cell is a \emph{jump point}, so one JPS
successor may represent many grid moves.

Later work decomposes JPS into a canonical ordering and a jumping policy
\cite{DBLP:conf/ijcai/SturtevantR16}, precomputes jump information
\cite{DBLP:conf/aips/HaraborG14}, and combines JPS-style pruning with
preprocessing in Jump Point Graphs \cite{DBLP:conf/ijcai/HaraborUSK19}.
All of these methods compute a single optimal path.

\subsection{Multi-Path and Homotopy-Aware Planning}

Algorithms for $k$ shortest paths enumerate paths in nondecreasing cost.
Yen's algorithm finds simple paths through root--spur deviations
\cite{repec:inm:ormnsc:v:17:y:1971:i:11:p:712-716}: it fixes each prefix
of the last accepted path, excludes the outgoing edges already used
after it, and queues a shortest spur path to the goal. Eppstein's
algorithm \cite{DBLP:journals/siamcomp/Eppstein98} and K$^*$
\cite{DBLP:journals/ai/AljazzarL11} enumerate paths that need not be
simple. On a grid, all of them treat two paths as different even if they
differ only in move order.

Alternative-route methods seek a few short and mutually different
paths: locally optimal routes with bounded stretch on road networks
\cite{DBLP:journals/jea/AbrahamDGW13}, $k$ paths with limited overlap or
high diversity
\cite{DBLP:journals/vldb/ChondrogiannisBGLB20,DBLP:journals/tkde/LiuJYZ18},
diverse shortest paths \cite{DBLP:conf/aaai/HanakaKKLO22}, and
alternative paths on game maps \cite{DBLP:journals/www/LiCALL23}. They
optimize a dissimilarity objective, whereas MS-JPS separates routes by
homotopy class.

Homotopy-aware planning distinguishes paths by how they pass obstacles.
Search-based methods augment graph states, including discretized grid
cells, with a topological signature to find least-cost paths in
specified or distinct homotopy classes
\cite{DBLP:conf/aaai/BhattacharyaKL10,DBLP:journals/arobots/BhattacharyaLK12,DBLP:journals/amai/BhattacharyaG18}.
In continuous polygonal domains, geometric algorithms compute $k$
shortest paths, including homotopically distinct ones
\cite{DBLP:conf/soda/Eriksson-BiqueHPSSTVY15}.
In robotics, finding $k$ shortest paths in pairwise distinct homotopy
classes is known as $k$-shortest non-homotopic path planning. Yang
et al.~\shortcite{DBLP:conf/icra/YangHWX24} avoid signatures by growing a
tree of visibility regions whose branches are locally shortest paths of
distinct homotopy classes; they minimize Euclidean length in a polygonal
free space. Liu et al.~\shortcite{DBLP:journals/ras/LiuZSFZCT27}
decompose such a space into convex regions and run an A$^*$-like search
over region sequences without backtracking, each of which identifies one
class. MS-JPS works directly on the 8-connected grid: JPS pruning
leaves exactly one walk to the goal per class, and the classes are
ordered by their exact least grid cost.
Closest to our work, Multiple
JPS continues a JPS search up to a cost bound slightly above the grid
optimum and collects the near-optimal grid paths into a subgraph; the
homotopy classes of these paths then prune anytime sampling-based
planners \cite{LiuZQ21}. Multiple JPS returns one subgraph for a fixed
bound, whereas MS-JPS enumerates one route per class in nondecreasing
cost without a bound.

In robot reconfiguration, Abrams and Ghrist~\shortcite{AbramsG04} show
that each homotopy class of a state complex contains a unique normal
cube path, which minimizes the number of parallel steps, and reach it by
local shortening. We show that JPS pruning enforces this normal form on
grids, prove that it also minimizes octile cost, and use it to enumerate
homotopy classes.

\section{One Walk per Homotopy Class}\label{sec:canonical}

JPS removes more than move-order permutations: it also prunes moves
that admit a strictly shorter local bypass. This section states what
survives: exactly one walk per homotopy class. The proofs follow in
Section~\ref{sec:proof}.

A move $x\to n$ of a
walk entered from $p$ is \emph{pruned} if $n$ is neither a natural nor a
forced neighbor of $x$ with parent $p$; the first move from $s$ is never
pruned. A walk is \emph{JPS-canonical}, or \emph{canonical} for short,
if none of its moves is pruned. Canonicity is a local property of
consecutive moves and says nothing about repeated vertices.

\begin{theorem}[Unique canonical walks]\label{thm:canonical}
Every homotopy class $H$ of $s$--$g$ walks contains exactly one
canonical walk $N_H$.
\end{theorem}

The goal plays no role in the definition of a canonical walk, so the
theorem holds for every vertex $v$ in place of $g$. A pair of a vertex $v$
and a homotopy class of walks from $s$ to $v$ is exactly a state of
homotopy-augmented search. JPS pruning thus leaves one path from the start
to each of these states. In Figure~\ref{fig:overview}(a), the thick path is
the only canonical walk of its class. The four walks in
Figure~\ref{fig:overview}(b) are all canonical, one in each of four
classes: walk~4 passes the gap twice, but its extra round puts it in a class
of its own.

Every walk can be rewritten into the canonical walk of its class.
When JPS prunes $x\to n$ after $p\to x$, an \emph{exchange} replaces
$p\to x\to n$ by a homotopic walk from $p$ to $n$. It either strictly
reduces the cost or swaps a straight move followed by a diagonal move
into diagonal-first order; Harabor and
Grastien~\shortcite[Algorithm~3]{DBLP:conf/aaai/HaraborG11} use the same
swap on optimal paths. In Figure~\ref{fig:pruning_rules}(a), for example,
the moves from cell~4 through $x$ to cell~2 are replaced by one diagonal
move. In Figure~\ref{fig:pruning_rules}(c), the obstacle at cell~1 rules
this out, and JPS keeps the move to cell~2. Section~\ref{sec:proof} shows
that every pruned move admits an exchange.

\begin{corollary}[Normal form]\label{cor:optimal}
Applying exchanges to an $s$--$g$ walk $P$ until none applies always ends at
$N_{[P]}$, the \emph{normal form} of $P$, and $c(N_{[P]})\le c(P)$. Hence
$c(N_H)=d(H)$ for every class $H$, and two walks are homotopic if and
only if they have the same normal form.
\end{corollary}

\section{MS-JPS: Enumerating Homotopy Classes}

MS-JPS searches the graph of JPS successors without duplicate detection.
The walks from $s$ to $g$ in this graph correspond one-to-one to the
canonical walks (Lemma~\ref{lem:macro}), so by
Theorem~\ref{thm:canonical} the search meets every homotopy class exactly
once.

\subsection{The JPS-Induced Macro-Graph}

A \emph{state} $(v,d)$ pairs a vertex with its incoming direction, as in
the direction-extended graph of Harabor
\emph{et al.}~\shortcite{DBLP:conf/ijcai/HaraborUSK19}, because JPS may
generate different successors at one vertex for different arrival
directions. Let $\mathcal{S}$ be the set of states. At $(s,\bot)$
all legal directions are \emph{allowed}. At any other $(v,d)$, the
allowed directions are the legal natural and forced directions for $p=v-d$.

The \emph{macro-graph} of a query $(s,g)$ has a \emph{macro-edge} from
$(v,d)$ to $(u,d')$ if the jump from $(v,d)$ in an allowed
direction $d'$ returns the jump point $u$. The macro-edge represents the
grid moves of the jump and has their total cost $c(v,u)$. Jumps stop at
$g$, but a walk may pass through $g$ and continue. A \emph{macro-walk} is
a walk in the macro-graph from $(s,\bot)$; it may revisit states.
Replacing each macro-edge by the grid moves it represents gives the
\emph{expanded walk} of the macro-walk, which has the same cost.

\begin{lemma}[Macro-walks are canonical walks]\label{lem:macro}
The expanded walk of every macro-walk is canonical, and every canonical
$s$--$g$ walk is the expanded walk of exactly one macro-walk.
\end{lemma}

\begin{proof}
An expanded walk turns only at jump points and only in natural or forced
directions, so none of its moves is pruned. Conversely, follow a canonical
$s$--$g$ walk $W$ by jumping in the direction of its next move. We must
show that no jump runs past $g$ or a turn of $W$. Jumps stop at $g$. After
a straight move, a turn of $W$ is forced, so the jump stops there. After a
diagonal move, $W$ turns into a component of the diagonal and runs straight
to $g$ or to a forced turn. The scan along that component therefore
succeeds, so the jump stops there too. If a jump stops before a turn, the
next one continues in the same direction. Each jump is determined by $W$,
so the macro-walk is unique.
Harabor and Grastien~\shortcite[Lemma~1]{DBLP:conf/aaai/HaraborG11}
show that optimal diagonal-first paths turn only at jump points.
\end{proof}

\subsection{Best-First Enumeration}

MS-JPS (Algorithm~\ref{alg:msjps}) runs A$^*$ over labels, each a macro-walk
given by its last state, its cost, and a pointer to its parent label. A label of cost $c$ at a vertex $v$ has the $f$-value
$c+h(v)$, where $h(v)$ is the octile distance from $v$ to $g$. Labels are
never merged, and the search keeps no visited set. When a label at $g$ leaves
OPEN, MS-JPS reports its expanded walk; it then expands this label like
any other, so that walks through $g$ remain available. Each request for
another route resumes the search where the previous one stopped. For
top-$k$ queries, a cap $k$ limits how often each state is
expanded, as in m-A$^*$ \cite{FlerovaMD16}, and the search stops after its $k$-th report.

\begin{algorithm}[t]
\caption{MS-JPS}
\label{alg:msjps}
\KwIn{start $s$, goal $g$, cap $k$ ($k=\infty$ for no cap)}
\KwOut{a stream of walks, one per homotopy class}
OPEN $\gets\{\langle(s,\bot),\,0,\,\mathrm{nil}\rangle\}$\;
$n(\sigma)\gets0$ for every state $\sigma$\;
\While{OPEN is not empty}{
    $L=\langle(v,d),\,c,\,\cdot\rangle\gets$ pop a label with least $f$\;
    \lIf{$n(v,d)=k$}{\textbf{continue}}
    $n(v,d)\gets n(v,d)+1$\;
    \If{$v=g$}{
        \textbf{report} the expanded walk of $L$\;
        \lIf{$k$ walks have been reported}{\textbf{stop}}
    }
    \ForEach{allowed direction $d'$ at $(v,d)$}{
        $u\gets\textsc{Jump}(v,d',g)$\;
        \lIf{$u\neq\mathrm{nil}$}{push $\langle(u,d'),\,c+c(v,u),\,L\rangle$ into OPEN}
    }
}
\end{algorithm}

ChatGPT and Claude helped with the proof for the cap in
Theorem~\ref{thm:msjps} (see Use of AI).

\begin{theorem}[MS-JPS enumerates homotopy classes]\label{thm:msjps}
Without a cap, MS-JPS reports every homotopy class $H$ of $s$--$g$ walks
exactly once, by its canonical walk $N_H$ of cost $d(H)$, and in
nondecreasing order of $d(H)$. With a cap $k$, it reports canonical
walks of distinct classes, and for every $i\le k$ such that at least $i$
classes exist, the $i$-th report has the $i$-th smallest class cost.
\end{theorem}

\begin{proof}
Consider first the search without a cap. Labels form a tree in which
each label is a distinct macro-walk, and the reported labels are
exactly the macro-walks ending at $g$. By
Lemma~\ref{lem:macro} and Theorem~\ref{thm:canonical}, these correspond
one-to-one to homotopy classes, and by Corollary~\ref{cor:optimal} the
walk reported for $H$ costs $d(H)$. The heuristic $h$ is consistent
and vanishes at $g$, so popped $f$-values never decrease and reports
appear in nondecreasing cost. Every macro-edge costs at least one, so
only finitely many labels lie below any cost bound, and every class is
eventually reported.

With a cap, we analyze the search run until OPEN is empty; it ends
after at most $k|\mathcal{S}|$ expansions, and stopping it at the
$k$-th report does not change its first $k$ reports. It still reports
distinct classes at their class costs, in nondecreasing order. We show that
for every macro-walk $W$ to $g$ that is not reported, at least $k$
macro-walks of cost at most $c(W)$ are reported. When the first discarded
prefix of $W$ is popped, $k$ labels have already been expanded at its
state. Their costs are no larger, since $h$ is fixed there and popped
$f$-values never decrease. Follow the rest of $W$ one macro-edge at a time. Successors depend
only on the state, so the next macro-edge extends these $k$ labels to $k$
distinct labels, each costing at most as much as the corresponding prefix
of $W$. Either all of them are expanded, or one is discarded, and then $k$
labels of no larger cost have been expanded at its state. We continue with
these $k$ labels, and at $g$ they are the claimed reports. Hence, for $c$
equal to the $i$-th smallest class cost, $i\le k$, at least $i$ reports
cost at most $c$. At most $i-1$ classes cost less, so the $i$-th report costs $c$.
\end{proof}

The theorem holds for
every prefix of the output, so a time budget only decides how many
classes are reported. If several classes share the cost $c_k$, the
theorem fixes the costs of the first $k$ reports, not which of the
tied classes they are. Without a cap, the number of labels can grow
exponentially with the cost bound, as can the number of classes.

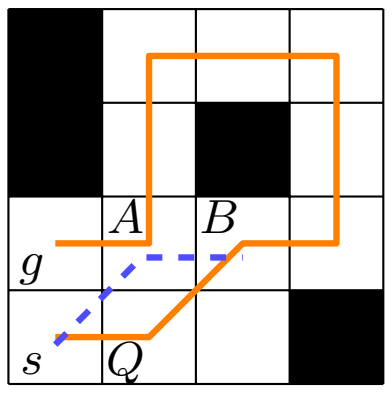
\begin{figure}[t]
    \centering
    \begin{tikzpicture}[scale=0.62]
        \fill[black] (0,3) rectangle (1,4);
        \fill[black] (0,2) rectangle (1,3);
        \fill[black] (2,2) rectangle (3,3);
        \fill[black] (3,0) rectangle (4,1);
        \draw (0,0) grid (4,4);
        \draw[very thick, orange, line join=round]
            (0.5,0.5) -- (1.5,0.5) -- (2.5,1.5) -- (3.5,1.5) -- (3.5,3.5)
            -- (1.5,3.5) -- (1.5,1.5) -- (0.5,1.5);
        \draw[very thick, blue!70, dashed, line join=round]
            (0.5,0.42) -- (1.42,1.35) -- (2.5,1.35);
        \node[font=\small] at (0.25,0.22) {$s$};
        \node[font=\small] at (0.25,1.22) {$g$};
        \node[font=\small] at (1.25,0.22) {$Q$};
        \node[font=\small] at (1.25,1.78) {$A$};
        \node[font=\small] at (2.25,1.78) {$B$};
    \end{tikzpicture}
    \caption{A homotopy class whose canonical walk is not simple. Black
cells are blocked. The orange path is simple, but its
east-then-northeast turn at $Q$ is pruned because $g$ is traversable.
MS-JPS reports the class by its canonical walk, which starts $s,A,B$
(dashed) and revisits $A$ after circling the central obstacle.}
    \label{fig:omitted}
\end{figure}

\subsection{Simple Routes}
Walks that wind around an obstacle a different number of times lie in
different classes, as walks~1 and~4 in Figure~\ref{fig:overview}(b). If the
component of $X$ that contains $s$ and $g$ has a hole, there are therefore
infinitely many classes, and without a cap the search never terminates. If a
reported walk visits a vertex twice, the loop between the two visits
cannot be contracted in $X$; otherwise, deleting it would give a cheaper
walk in the same class.

Applications that do not want such routes can use a \emph{vertex filter},
which discards a label as soon as its walk repeats a grid vertex. It keeps
exactly the classes with a simple canonical walk and still reports them in
nondecreasing cost.
The cheaper \emph{jump-point filter} checks only the jump points of the
macro-walk and misses repetitions inside a jump. Either filter leaves
finitely many macro-walks, so the search terminates without a cap. With a
cap, the guarantee of Theorem~\ref{thm:msjps} no longer applies: whether a
label can be extended then depends on its whole walk, not only on its
state, so a discarded label may reach $g$ where the $k$ labels expanded
before it cannot.

MS-JPS applies neither filter, because both can drop a class that
contains a simple path (Figure~\ref{fig:omitted}). In the class shown, the
canonical walk turns at the jump point $A$ twice, so both filters drop it.
Section~\ref{sec:quality}
gives a lower bound on how often a class admits a simple least-cost
walk but has a nonsimple canonical walk. Neither filter drops a
class of cost $d^\star$, since every shortest $s$--$g$ walk is simple.

\section{Why One Walk per Class}\label{sec:proof}

After developing MS-JPS, we conjectured from its output that it
enumerates every homotopy class exactly once, but we had no proof.
ChatGPT found the paper by Niblo and
Reeves~\shortcite{NibloR98} and connected their uniqueness theorem
for normal cube paths to JPS pruning (see Use of AI).

Lemma~\ref{lem:normal} shows that JPS pruning is equivalent to
cubical normality. This lets us apply the uniqueness theorem to
each homotopy class (Theorem~\ref{thm:canonical}). The lemma also
gives the local exchanges that prove optimality (Corollary~\ref{cor:optimal}).

\subsection{Normal Cube Paths}

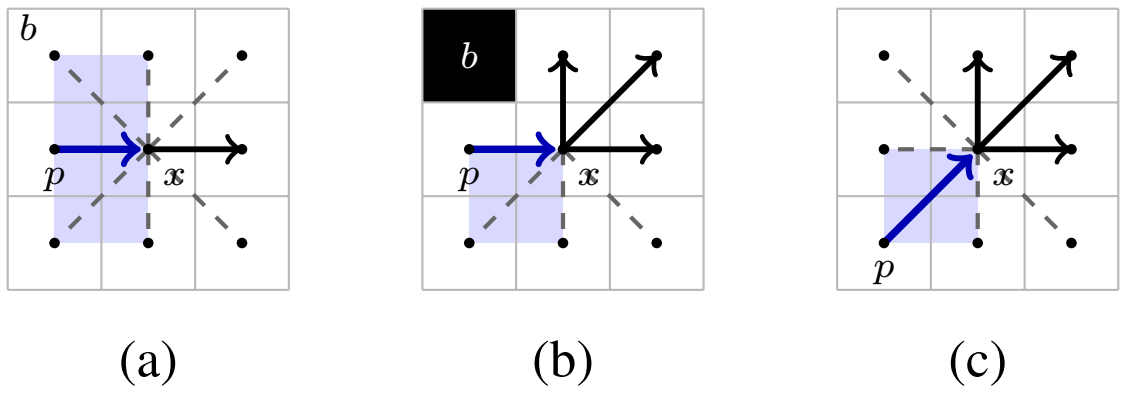
\begin{figure}[t]
    \centering
    \tikzset{
        cell/.style={draw=gray!55},
        star/.style={fill=blue!15},
        inmove/.style={line width=1.4pt, blue!70!black, ->},
        keep/.style={line width=1.1pt, ->},
        prune/.style={line width=0.8pt, gray!80!black, dashed},
        vtx/.style={fill=black}
    }
    \begin{minipage}{0.32\columnwidth}
        \centering
        \begin{tikzpicture}[scale=0.62]
            \useasboundingbox (-0.05,-0.3) rectangle (3.05,3.05);
            \fill[star] (0.5,0.5) rectangle (1.5,2.5);
            \draw[cell] (0,0) grid (3,3);
            \draw[prune] (1.5,1.5) -- (1.5,2.5);
            \draw[prune] (1.5,1.5) -- (2.5,2.5);
            \draw[prune] (1.5,1.5) -- (0.5,2.5);
            \draw[prune] (1.5,1.5) -- (1.5,0.5);
            \draw[prune] (1.5,1.5) -- (2.5,0.5);
            \draw[prune] (1.5,1.5) -- (0.5,0.5);
            \draw[keep] (1.5,1.5) -- (2.5,1.5);
            \draw[inmove] (0.5,1.5) -- (1.42,1.5);
            \foreach \i in {0,1,2}
                \foreach \j in {0,1,2}
                    \fill[vtx] (\i+0.5,\j+0.5) circle (1.6pt);
            \node[font=\scriptsize] at (0.5,1.18) {$p$};
            \node[font=\scriptsize] at (1.78,1.2) {$x$};
            \node[font=\scriptsize] at (0.22,2.8) {$b$};
        \end{tikzpicture}

        (a)
    \end{minipage}%
    \begin{minipage}{0.32\columnwidth}
        \centering
        \begin{tikzpicture}[scale=0.62]
            \useasboundingbox (-0.05,-0.3) rectangle (3.05,3.05);
            \fill[star] (0.5,0.5) rectangle (1.5,1.5);
            \fill[black] (0,2) rectangle (1,3);
            \draw[cell] (0,0) grid (3,3);
            \draw[prune] (1.5,1.5) -- (1.5,0.5);
            \draw[prune] (1.5,1.5) -- (2.5,0.5);
            \draw[prune] (1.5,1.5) -- (0.5,0.5);
            \draw[keep] (1.5,1.5) -- (2.5,1.5);
            \draw[keep] (1.5,1.5) -- (1.5,2.5);
            \draw[keep] (1.5,1.5) -- (2.5,2.5);
            \draw[inmove] (0.5,1.5) -- (1.42,1.5);
            \foreach \i/\j in {0/0,1/0,2/0,0/1,1/1,2/1,1/2,2/2}
                \fill[vtx] (\i+0.5,\j+0.5) circle (1.6pt);
            \node[font=\scriptsize] at (0.5,1.18) {$p$};
            \node[font=\scriptsize] at (1.78,1.2) {$x$};
            \node[font=\scriptsize, white] at (0.5,2.5) {$b$};
        \end{tikzpicture}

        (b)
    \end{minipage}%
    \begin{minipage}{0.32\columnwidth}
        \centering
        \begin{tikzpicture}[scale=0.62]
            \useasboundingbox (-0.05,-0.3) rectangle (3.05,3.05);
            \fill[star] (0.5,0.5) rectangle (1.5,1.5);
            \draw[cell] (0,0) grid (3,3);
            \draw[prune] (1.5,1.5) -- (0.5,1.5);
            \draw[prune] (1.5,1.5) -- (1.5,0.5);
            \draw[prune] (1.5,1.5) -- (0.5,2.5);
            \draw[prune] (1.5,1.5) -- (2.5,0.5);
            \draw[keep] (1.5,1.5) -- (2.5,1.5);
            \draw[keep] (1.5,1.5) -- (1.5,2.5);
            \draw[keep] (1.5,1.5) -- (2.5,2.5);
            \draw[inmove] (0.5,0.5) -- (1.44,1.44);
            \foreach \i in {0,1,2}
                \foreach \j in {0,1,2}
                    \fill[vtx] (\i+0.5,\j+0.5) circle (1.6pt);
            \node[font=\scriptsize] at (0.5,0.18) {$p$};
            \node[font=\scriptsize] at (1.78,1.2) {$x$};
        \end{tikzpicture}

        (c)
    \end{minipage}
    \caption{JPS pruning as cubical normality at $x$, entered from $p$
(blue arrow). Dots are the vertices of $X$, black cells are blocked, and
the star of the incoming cube is shaded blue. JPS keeps the solid moves,
whose cubes meet the star only in $x$, and prunes the dashed moves, whose
cubes share an edge with it. (a)~Straight move, $b$ traversable.
(b)~Straight move, $b$ blocked. (c)~Diagonal move.}
    \label{fig:normality}
\end{figure}

A cube complex is a space built by gluing cubes along their faces.
The cubes of $X$ (Section~\ref{sec:problem}) are its vertices, edges, and filled squares.
Each move has its own cube: the edge that a straight move
traverses, or the square that a diagonal move crosses. At an intermediate vertex $x$ of a walk, let
$C$ be the cube of the move into $x$ and $C'$ the cube of the move out of
$x$. The \emph{star} of $C$ is the union of all cubes containing $C$: the crossed square for a diagonal
move, and the traversed edge with the filled squares beside it for a
straight move (shaded blue in Figure~\ref{fig:normality}). The walk is
a \emph{normal cube path} if at every such $x$, $C'$ meets the
star of $C$ only in $x$ (we do not take the star of $C'$). Intuitively, the next move neither undoes part of the
current one nor contains a straight step that could have been combined with
the current one into a diagonal.

\begin{lemma}[JPS pruning is cubical normality]\label{lem:normal}
Let $p\to x\to n$ be consecutive legal moves of a walk. JPS prunes
$x\to n$ if and only if the normality condition fails at $x$. In that case,
the move admits an exchange.
\end{lemma}

\begin{proof}
Any two cubes of $X$ that contain $x$ either meet only in $x$ or share an
edge at $x$. Thus the normality condition fails at $x$ exactly when $C'$
and the star of $C$ share an edge.

First suppose that the move to $n$ reverses a component of the move from
$p$, for example, a northeast move followed by a west move. JPS prunes it,
and $C'$ shares an edge $xy$ with $C$ itself. Replace $p\to x\to n$ by
$p\to y\to n$, omitting steps of length zero. Each diagonal move becomes
straight and each straight move disappears, so the cost strictly decreases.

Now suppose that the move reverses no component. After a diagonal move,
only the three natural directions remain, and all satisfy normality
(Figure~\ref{fig:normality}(c)). Continuing straight after a straight move
is likewise natural and normal.

There remain the turns after a straight move. By symmetry, let the walk
enter $x$ from the west and turn north or northeast, and let $y$ and $b$ be
the cells north of $x$ and $p$. Since the
turn is legal, $y$ is traversable. The only possible shared edge is $xy$.
If $b$ is blocked (Figure~\ref{fig:normality}(b)), the turn is forced, and normality holds because $xy$ is
not in the star. If $b$ is traversable (Figure~\ref{fig:normality}(a)), the turn is not forced, so JPS
prunes it, and normality fails because $xy$ is in the star. For a north
turn, the diagonal $p\to y$ replaces both moves at lower cost. For a
northeast turn, $p\to y\to n$ makes the same two moves with the diagonal
first, at equal cost.

In each replacement, both walks lie in one cube or in two cubes sharing an
edge, a contractible set, so they are homotopic.
\end{proof}

\subsection{Uniqueness and Optimality}

\begin{proof}[Proof of Theorem~\ref{thm:canonical}]
Following Abrams and Ghrist~\shortcite{AbramsG04}, we lift walks to the
universal cover $\widetilde{X}$ of the component of $X$ that contains $s$
and $g$. Fix a lift $\tilde{s}$ of $s$. The cover unrolls $X$ around its
holes, so that walks of different classes, lifted from $\tilde{s}$, end at
different vertices. All walks in $H$ lift to walks ending at one lift
$\tilde{g}_H$ of $g$. Conversely, walks whose lifts end at the same vertex are homotopic because
$\widetilde{X}$ is simply connected.

We now show that exactly one normal cube path joins $\tilde{s}$ to
$\tilde{g}_H$. The link of a vertex of $X$ is the graph whose vertices are
the edges at that vertex and whose edges are the filled squares at it.
Every link is a subgraph of a four-cycle, so it contains no triangle and is
a flag complex. By Gromov's link condition, $\widetilde{X}$ is a CAT(0) cube
complex \cite{Gromov87,BridsonH99}, in which any two vertices are joined by
exactly one normal cube path \cite[Proposition 3.3]{NibloR98}.

Finally, normality depends only on the cubes at each vertex and their
inclusions, which the covering map preserves. Thus a walk is a normal cube
path exactly when its lift is. By Lemma~\ref{lem:normal}, the unique normal
cube path from $\tilde{s}$ to $\tilde{g}_H$ projects to the unique canonical
walk in $H$.
\end{proof}

\begin{proof}[Proof of Corollary~\ref{cor:optimal}]
By Lemma~\ref{lem:normal}, every pruned move admits an exchange. Each
exchange keeps the class and either lowers the cost or keeps it and
lowers by one the number of pairs $i<j$ in which move $i$ is straight
and move $j$ is diagonal. Every move costs at least one, so only
finitely many walks from $s$ cost at most $c(P)$, and the cost can drop
only finitely often. The process stops at a walk of class
$[P]$ without pruned moves, which is $N_{[P]}$ by
Theorem~\ref{thm:canonical}. The rest follows since $N_H$ lies in $H$.
\end{proof}

Lemma~\ref{lem:normal} depends on strict no-corner-cutting. If corner
cutting were allowed, a diagonal move could pass a blocked cell and
would no longer cross a filled square of $X$.

\section{Experimental Evaluation}

We evaluate MS-JPS on MovingAI benchmark maps
\cite{sturtevant2012benchmarks} with 8-connected movement, octile costs,
and strict no-corner-cutting. We retain maps with at least 500 valid
scenarios, which leaves 612 maps in ten datasets, and group them into five
families: Random, Maze, Room, Street, and Game (Baldur's Gate, Dragon Age,
StarCraft, and Warcraft~III). Table~\ref{tab:e1} lists the mean number of
holes of $X$ per map, that is, of bounded components of the plane minus
$X$. The scenario files of these maps contain 1.68 million queries. We
select 50 queries per map, stratified by the path cost listed in the file:
we sort the scenarios by this cost, divide them into 50 equal strata, and
take the middle scenario of each, so the queries cover the full range of
path lengths. When the queries of each map are resampled with replacement,
the 95\% bootstrap confidence interval of every median speedup in
Table~\ref{tab:e1} lies within 10\% of its value, and within 4\% in the
top-10 run. We report medians because per-query times and speedups are
heavily skewed.

All runtimes are wall-clock times on an AMD Ryzen 7 9700X CPU with
32\,GB of RAM. Both methods are single-threaded and alternate in running
first. Both keep OPEN in a binary heap ordered by $f$-value, break ties in
favor of the larger cost so far, and leave remaining ties to the heap
order. Per-map preprocessing, at most 8\,ms for MS-JPS and 70\,ms for the
baseline, is not counted. Each query budget includes query setup, search,
reconstruction of each explicit walk, and the test whether it is simple. A
class counts only if delivery finishes before the deadline.

\subsubsection{Baseline}

The baseline is homotopy-augmented A$^*$ over pairs of a grid cell and a
topological signature of the path so far
\cite{DBLP:conf/aaai/BhattacharyaKL10,DBLP:journals/arobots/BhattacharyaLK12}. The homology signature used there can merge distinct
homotopy classes \cite{DBLP:journals/arobots/BhattacharyaLK12}, so we follow Bhattacharya and
Ghrist~\shortcite{DBLP:journals/amai/BhattacharyaG18} and use reduced crossing words, which separate all
homotopy classes.

From a blocked cell in each hole of $X$, draw a vertical ray out of
the map \cite{DBLP:conf/icra/KimBK14,DBLP:journals/amai/BhattacharyaG18}.
With cell centers at integer coordinates, choose distinct nonintegral
$x$-coordinates for the rays. Each connected piece of a ray in $X$
has its own letter. Walks record oriented crossings and cancel adjacent
inverse letters.

Two maximal vertical runs of vertices in adjacent columns share at most one
strip of $X$: a rectangle or a single horizontal edge. Collapsing each run
to a vertex and each strip to an edge gives a graph homotopy equivalent to
$X$. Each edge carries the letters of the rays that cross its strip, in a
fixed order. Traversing it backward reverses the order and inverts each
letter. No two edges share a letter. Unlabeled edges form a forest:
a simple cycle of them would correspond to a noncontractible simple loop
in $X$, enclosing a hole whose ray must cross the loop. After
contracting this forest, inverse letters become adjacent only when a walk
retraces an edge, so canceling them amounts to deleting backtracks. Thus the reachable
pairs $(v,w)$ with $w$ reduced correspond one-to-one to homotopy
classes of walks from $s$ to $v$.

The baseline uses the same heuristic $h$ as MS-JPS and merges duplicate
pairs, keeping the cheapest walk. It continues past the goal and records a
class whenever a pair $(g,w)$ leaves OPEN, in nondecreasing order of
$d(H)$. Each recorded walk is a least-cost walk of its class and may repeat
vertices. For top-$k$ queries, it expands each vertex at most $k$ times and
stops after $k$ classes. The proof of Theorem~\ref{thm:msjps} carries over:
at a vertex, the first $k$ expansions have distinct words and cost no more
than any discarded state, and appending a common suffix keeps the words
distinct by right cancellation.

We do not compare with Yang et al.~\shortcite{DBLP:conf/icra/YangHWX24} and
Liu et al.~\shortcite{DBLP:journals/ras/LiuZSFZCT27}: they order classes by
Euclidean length, so their first $k$ classes can differ from the $k$
cheapest on the grid.

\subsubsection{Measurements}

We make three runs. The first two use all queries and a budget of 500\,ms
per query, which suits online use. By Theorem~\ref{thm:msjps}, a deadline
only limits how many classes MS-JPS reports; those it reports are still the
cheapest, in order of cost.

\emph{Uncapped run.} Both methods enumerate classes without a cap. We
also evaluate the classes with a
simple canonical walk separately. For the baseline, we identify them after
the run by rewriting each recorded walk to its normal form
(Corollary~\ref{cor:optimal}); delivery times are unchanged.

\emph{Top-10 run.} Both methods cap expansions at $k=10$ and stop at
the tenth class.

\emph{Cost-window run.} To compare complete sets of classes, this run asks
for every class of cost at most $1.1\,d^\star$. It uses up to five maps per
dataset and ten of the queries per map. Each method receives one 10\,s budget. Its first
delivered class determines $d^\star$ and sets the window
$c_{\max}=1.1\,d^\star$. The same search then continues and completes the
window when OPEN is empty or its minimum $f$-value exceeds $c_{\max}$ by
more than $10^{-6}$, a tolerance that both methods share. On queries where
both complete, we check that MS-JPS reports exactly the baseline's classes,
each at cost $d(H)$. On the same queries, we run both methods with the cap
$k=10$ and check that their first $m$ reports have the $m$ smallest class
costs of the window, where $m$ is the smaller of 10 and its class count.

For the first two runs and the windows that both methods complete, we
compute MS-JPS signatures after the search to check for duplicate classes
and match them with the baseline's classes.

\subsection{Class Discovery}

Table~\ref{tab:e1} summarizes the first two runs. Without a cap, whenever
the baseline reached rank 1, 2, 5, or 10 within 500\,ms, so did MS-JPS. On
room, street, and game maps, MS-JPS delivered the tenth class with median
speedups of 38 to 55, and it delivered a median of about 6{,}300 to 8{,}400
classes per query against 37 to 106.

\begin{table*}[t]
\centering
\small
\setlength{\tabcolsep}{4pt}
\begin{tabular}{@{}lrr ccrr ccrcr@{}}
\toprule
 & & & \multicolumn{4}{c}{Uncapped run: 500\,ms} & \multicolumn{5}{c}{Top-10 run: 500\,ms, cap $k=10$} \\
\cmidrule(lr){4-7}\cmidrule(l){8-12}
Family & Maps & Holes & $\geq$1 class (\%) & Classes & $\times_1$ & $\times_{10}$
 & Timed out (\%) & $t_{10}$ (ms) & $\times_{10}$ & Labels / states & $c_{10}/c_1$ \\
\midrule
Random & 70 & 13{,}315 & \pair{1.75em}{20.5}{16.8} & \pair{2em}{0}{0} & 5.5 & 5.5 & \pair{1.25em}{0.0}{7.6} & \pair{1.75em}{33.4}{58.1} & 1.8 & \pair{2em}{258k}{236k} & 1.00 \\
Maze & 60 & 0 & \pair{1.75em}{100}{100} & \pair{2em}{1}{1} & 16.1 & -- & \pair{1.25em}{0.0}{0.0} & \pair{1.75em}{0.63}{14.8\rlap{$^\dagger$}} & 15.8$^\dagger$ & \pair{2em}{4.4k}{221k} & -- \\
Room & 40 & 776 & \pair{1.75em}{77.7}{63.6} & \pair{2em}{6277}{37} & 31.6 & 54.9 & \pair{1.25em}{0.0}{1.2} & \pair{1.75em}{1.65}{70.8} & 22.6 & \pair{2em}{2.5k}{270k} & 1.03 \\
Street & 90 & 46 & \pair{1.75em}{98.6}{95.7} & \pair{2em}{8380}{106} & 27.6 & 51.7 & \pair{1.25em}{0.0}{3.5} & \pair{1.75em}{0.64}{32.7} & 48.6 & \pair{2em}{1.1k}{133k} & 1.14 \\
Game & 352 & 36 & \pair{1.75em}{87.1}{80.9} & \pair{2em}{6981}{102} & 19.7 & 38.1 & \pair{1.25em}{0.0}{1.6} & \pair{1.75em}{0.57}{20.9} & 27.7 & \pair{2em}{1.2k}{92k} & 1.17 \\
\bottomrule
\end{tabular}
\caption{Class discovery by family, as MS-JPS / baseline where two
values are given; 50 queries per map. Holes: mean number per map. Uncapped run: percentage of queries with
at least one class within 500\,ms; median number of classes delivered;
median ratio $\times_k$ of the baseline's to MS-JPS's delivery time of
the $k$-th class over the queries on which both deliver it. Top-10 run:
percentage of queries that reached the deadline with fewer than ten
classes; median delivery time of the
tenth class and median time ratio over the queries on which both
deliver it; median number of labels created by MS-JPS and of states
created by the baseline; median stretch $c_{10}/c_1$ over queries where MS-JPS delivers ten classes.
$^\dagger$Maze maps have one class per query; the values refer to it.}
\label{tab:e1}
\end{table*}

\begin{table}[t]
\centering
\small
\setlength{\tabcolsep}{3.5pt}
\begin{tabular}{@{}lrcrrrr@{}}
\toprule
Family & Queries & Completed & $\times$ & Classes & Simple & Tied \\
\midrule
Random & 50 & \pair{1.5em}{5}{5} & 4.5 & 560 & 100\% & 98\% \\
Maze & 50 & \pair{1.5em}{50}{50} & 35.7 & 50 & 100\% & 0\% \\
Room & 50 & \pair{1.5em}{37}{32} & 59.9 & 1915 & 89\% & 69\% \\
Street & 50 & \pair{1.5em}{49}{42} & 85.1 & 2319 & 97\% & 37\% \\
Game & 300 & \pair{1.5em}{270}{255} & 24.0 & 24426 & 48\% & 89\% \\
\bottomrule
\end{tabular}
\caption{Cost-window run with $c_{\max}=1.1\,d^\star$. Completed: queries on
which MS-JPS / the baseline found $d^\star$ and completed the window
within 10\,s. $\times$: median ratio of the baseline's to MS-JPS's
completion time over the queries both complete. Classes: classes in
these windows, all reported by both methods at equal cost and with the same normal
form. Simple: percentage of these classes whose
canonical walk is simple. Tied: percentage whose cost equals that of
another class in the window.}
\label{tab:e2}
\end{table}

With the cap $k=10$, MS-JPS finished every query within 500\,ms, whereas
the baseline timed out on 1.2 to 7.6\% of the queries in every family
except Maze. On room, street, and game maps, MS-JPS delivered the tenth
class in a median of 0.6 to 1.7\,ms, with median speedups of 23 to 49.
Across these families, the median baseline state count was 77 to 127 times
the median MS-JPS label count: MS-JPS creates labels only at the start and
at jump points, whereas the baseline creates a state for every cell that it
reaches under each word. Maze maps have no holes, so each query has one
class, and the ratio of 16 reflects JPS against A$^*$.

With 13{,}315 holes per map on average, random maps are hard for both
methods. Without a cap, a search must expand everything with an $f$-value
below $d^\star$ before it reports a class, and with so many holes, a single
vertex accounts for many of these labels or states. MS-JPS delivered ten
classes on only 703 of the 3{,}500 queries. With the cap, it did so on all
3{,}500, but the median speedup was only 1.8: scattered obstacles keep jumps
short, and MS-JPS created about as many labels as the baseline created
states. On 69\% of these queries, all ten classes cost exactly $d^\star$.

MS-JPS completed every window that the baseline did and 27 more, and on the
windows both completed its median speedup was 24 to 85 on room, street, and
game maps (Table~\ref{tab:e2}).

\subsection{Exactness}

We found no duplicate MS-JPS classes in the uncapped or top-10 runs
or in any window both methods completed.
In the cost-window run, the two methods
found the same $d^\star$ on every query on which both found one. On the
384 queries on which both completed the window, MS-JPS reported exactly
the baseline's 29{,}270 classes, each at the same exact cost, and each
of its walks equals the normal form of the baseline's walk of the class
(Table~\ref{tab:e2}). The capped runs of both methods had the smallest
window costs at all 1{,}593 checked positions. In the uncapped run, both
methods reported a class on 23{,}397 queries. Below the smaller of their
last reported costs, they reported the same classes at the same
costs: 11.9 million classes on the 19{,}799 queries with a class in this
range. We compare reported costs exactly after each run using
straight and diagonal move counts, since many classes tie
(Table~\ref{tab:e2}).

\subsection{Route Quality and Simple Routes}\label{sec:quality}

In the top-10 run, the tenth class cost a median of 0 to 17\% more than the
shortest path, depending on the family (Table~\ref{tab:e1}). In the uncapped run, MS-JPS delivered a median of 41 classes with
a simple canonical walk within 500\,ms on game maps, against 6{,}981
classes in all. Counting only classes with simple canonical walks,
MS-JPS delivered the tenth such class with median speedups of 41 to 54
on room, street, and game maps. In
the cost windows, many classes have no simple canonical walk, in
particular on game maps (Table~\ref{tab:e2}). For 381 window classes
(1.3\%), the canonical walk revisits a vertex although the baseline's
least-cost walk of the class is simple, as in
Figure~\ref{fig:omitted}; the vertex filter would drop these classes. The
count is a lower bound, since we checked only this one walk of each class.

\section{Future Work}

By Corollary~\ref{cor:optimal}, every least-cost walk of a class can be
recovered from its canonical walk by undoing equal-cost exchanges, that
is, by restoring moves that JPS prunes. We plan to use this in two ways.
The first is to find a simple least-cost member, when one exists, for
classes whose canonical walk revisits a vertex. The second is local
repair: when a cell on a route becomes blocked, say by another
agent, a restored walk may avoid it at the same cost without a new
search.

Precomputed jumps \cite{DBLP:conf/aips/HaraborG14} could also speed up
the enumeration. Finally, it is open whether our results extend to
three-dimensional grids, where free space need not satisfy Gromov's link
condition.

\section*{Use of AI}

ChatGPT proposed the proof strategy for Lemma~\ref{lem:normal}, and Claude
helped polish the proof.
ChatGPT and Claude also helped with the proof for the cap $k$ in
Theorem~\ref{thm:msjps} and with the search for related work.
We used Claude to write the experimental code
and analyze the results. We checked each proof step, reviewed and
tested all generated code, and verified the analyses against the raw data.

\bibliographystyle{named}
\bibliography{ijcai27}

\end{document}